\documentclass[letterpaper]{article} 
\usepackage[preprint]{aaai2027}  
\usepackage[hyphens]{url}  
\usepackage{graphicx} 
\usepackage{natbib}  
\usepackage{caption} 
\usepackage{algorithm}
\usepackage{algorithmic}
\usepackage{multirow}

\usepackage{newfloat}
\usepackage{listings}
\DeclareCaptionStyle{ruled}{labelfont=normalfont,labelsep=colon,strut=off} 
\floatstyle{ruled}
\newfloat{listing}{tb}{lst}{}
\floatname{listing}{Listing}

\usepackage{booktabs}
\usepackage{amsmath}
\title{Bridging Geometry and Parameters: Asymmetric Prior Distillation for Aerodynamic Operator Learning}
\author{
    Han Xiao\textsuperscript{1}\equalcontrib,
    Zhenzhong Wang\textsuperscript{1}\equalcontrib,
    Yujiao Yang\textsuperscript{1},
    Chunhe Liu\textsuperscript{2},
    Min Jiang\textsuperscript{1}\corresponding
}
\affiliations{
    \textsuperscript{1}School of Informatics, Xiamen University\\
    \textsuperscript{2}Department of Mathematics, University of Hong Kong\\
    minjiang@xmu.edu.cn
}

\begin{document}

\maketitle

\begin{abstract}
Predicting high-fidelity physical fields over complex 3D geometries is critical for engineering design. Existing methods mainly rely on point clouds or meshes, leaving parameters such as dimensions and angles underused. Geometry describes what an object looks like, while these parameters directly indicate how its design changes. Processing the two sources in the same way can obscure the small but important signal carried by the parameters. We propose a framework that processes geometry and parameters asymmetrically, allowing each to contribute according to what it describes. Parameters first help the model identify geometric regions related to the current design change, connecting global changes with local physical responses. In the reverse direction, the overall shape helps the model understand how these parameters should affect the current object. This directed interaction preserves geometric detail while making parameter information more useful for field prediction. Our method achieves strong performance on DrivAerNet++ and competitive results on AirfRANS, with robust generalization and physical consistency. 
\end{abstract}


\section{Introduction}

Accurately predicting physical fields over complex geometries is important for many engineering applications, particularly aerodynamic design. In practice, engineers often need to evaluate many candidate geometries before finding a design that meets their objectives. High-fidelity numerical simulations can accurately predict the physical field for each geometry, but simulating each candidate individually is both time-consuming and computationally expensive~\cite{brunton2020mlfluid,duraisamy2019turbulence,karniadakis2021piml,luo2025transolverpp,alkin2025abupt}. The need for faster evaluation has motivated the development of data-driven surrogate models. These models learn to predict physical fields from existing simulation data, substantially reducing the time required to evaluate new designs~\cite{thuerey2020dlfluid,bhatnagar2019airfoil,sekar2019aero,jacob2022deep,li2023gino,wu2024transolver,wen2025gaot,curvo2026mspt}.

\begin{figure}[t]
\centering
\includegraphics[
width=\columnwidth,
height=0.5\textheight,
keepaspectratio
]{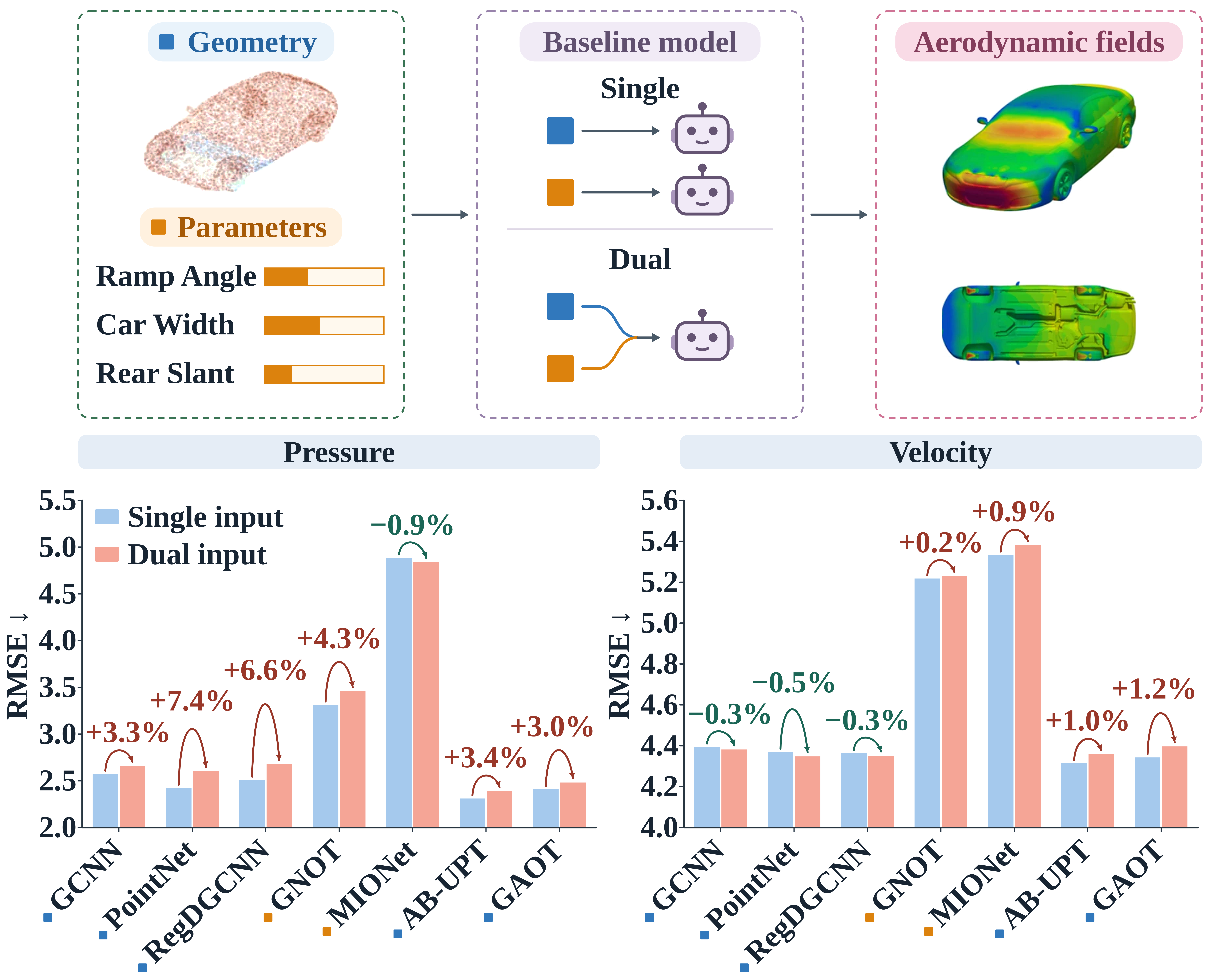}
\caption{Combining geometry and parameters often increases aerodynamic prediction error for baseline models. The WSS comparison is shown in Fig.~\ref{fig:dual}.}
\label{fig:motivation}
\end{figure}

In recent years, neural operators and geometric learning models have made substantial progress in physical field prediction~\cite{li2021fourierneuraloperatorparametric,lu2021deeponet,kovachki2023neural,li2023gino,wu2024transolver,mousavi2025rigno,luo2025transolverpp,xiao2026comnocommutatormemoryneural}. Because geometry provides the spatial detail needed to predict physical fields, most aerodynamic surrogates center on geometry. They use representations such as meshes and point clouds to learn how the field varies with geometry~\cite{alkin2025abupt,wen2025gaot,luo2025transolverpp,curvo2026mspt}. However, the parameters available in engineering design remain underused. Each parameter corresponds to a specific geometric feature, so comparing parameter values across designs directly reveals which features were adjusted~\cite{elrefaie2024drivaernetnips}.

Combining geometry and parameters effectively is challenging because they describe a design in different ways. As Figure~\ref{fig:motivation} shows, baseline models often incur higher aerodynamic prediction error when given both inputs than when given either geometry or parameters alone. A point cloud captures fine geometric detail through thousands of surface points, while a small set of parameters describes controlled changes to the shape. The influence of each parameter also varies across the surface. For example, changing the ramp angle primarily alters the shape near the ramp and, in turn, the local flow. The resulting flow response also depends on the surrounding geometry, so the same ramp angle can produce different responses across designs. A model must therefore identify the regions most affected by each parameter and use the point cloud of the current design to determine how a change in that parameter affects the local flow.

To this end, we let geometry and parameters interact in two directions. From parameters to geometry, the representation of each parameter guides the model toward the geometric regions relevant to that parameter, linking it to the local geometry and the physical response in those regions. From geometry to parameters, the model uses global geometric information from the point cloud to refine the parameter representations. In this way, parameters help the model identify which geometric regions to focus on, and geometry helps it determine how a parameter affects the physical response for the current geometry. This asymmetric interaction preserves the spatial detail of the point cloud while allowing the model to use parameter values directly.

We evaluate our method on two aerodynamic benchmarks. On DrivAerNet++~\cite{elrefaie2024drivaernetnips}, our method achieves state-of-the-art performance under the surrogate grid protocol. On AirfRANS~\cite{bonnet2022airfrans}, it also achieves highly competitive performance, showing that the same interaction mechanism is effective across different geometries and prediction tasks. Further evaluations show that our method generalizes well to geometries unseen during training and produces predictions with good physical consistency.

Our main contributions are as follows.
\begin{enumerate}
    \item We incorporate parameters into geometry-centered aerodynamic field prediction and clarify the complementary roles of geometry and parameters. Geometry provides spatial detail, while parameters directly describe controlled changes to the geometry.

    \item We propose an asymmetric interaction between geometry and parameters. Parameter representations guide the model toward geometric regions relevant to each parameter, and the model uses global geometric information to refine these representations.

    \item Our method achieves state-of-the-art performance on DrivAerNet++ under the surrogate grid protocol and highly competitive performance on AirfRANS. It also generalizes well to geometries unseen during training and maintains good physical consistency in its predictions.
\end{enumerate}

\section{Related Work}

\paragraph{Neural Operators.}
Neural operators learn mappings between function spaces, providing a framework for approximating the solution operators of parametric PDEs~\cite{kovachki2023neural}.
Spectral methods capture global interactions by transforming features into the frequency domain~\cite{li2021fourierneuraloperatorparametric,tran2023factorized}, while graph-based methods model spatial interactions through learned kernels~\cite{li2020multipole}.
A complementary family separates the encoding of input functions from the evaluation of the output field at query locations~\cite{lu2021deeponet,jin2022mionet,lu2022multifidelity}.
For aerodynamic prediction across designs, the operator must also account for changes in the domain on which the flow is defined.

\paragraph{Geometry-Aware Surrogates.}
Point- and mesh-based surrogates represent irregular domains through sampled coordinates or mesh connectivity, allowing predictions to follow the geometry of each design~\cite{kashefi2021point,pfaff2021learning,elrefaie2024drivaernet}.
Geometry-aware operator methods handle variation across domains by mapping physical coordinates to a shared computational domain or aggregating features over irregularly sampled points~\cite{li2023fourierdeformations,li2023gino,wu2024transolver}.
These approaches capture the shape of a given design, but typically leave implicit how individual parameters alter particular regions of its surface.

\paragraph{Geometry and Parameter Modeling.}
Parameterized surrogates commonly encode parameters in a separate branch or use them to modulate intermediate features~\cite{wang2026cross,zhou2025unisolver,kassai2024geps,wang2026endowingmolecularlanguagegeometry}.
Both strategies allow parameters to influence the predicted field, but generic conditioning leaves the model to infer where each parameter acts and how its effect depends on the rest of the geometry.
Our approach makes these dependencies explicit. Each parameter guides the extraction of features from the surface regions it affects, while the overall geometry provides the context for interpreting that parameter's effect on the local flow.

\begin{figure*}[!htbp]
    \includegraphics[
        width=\textwidth,
        height=0.36\textheight,
    ]{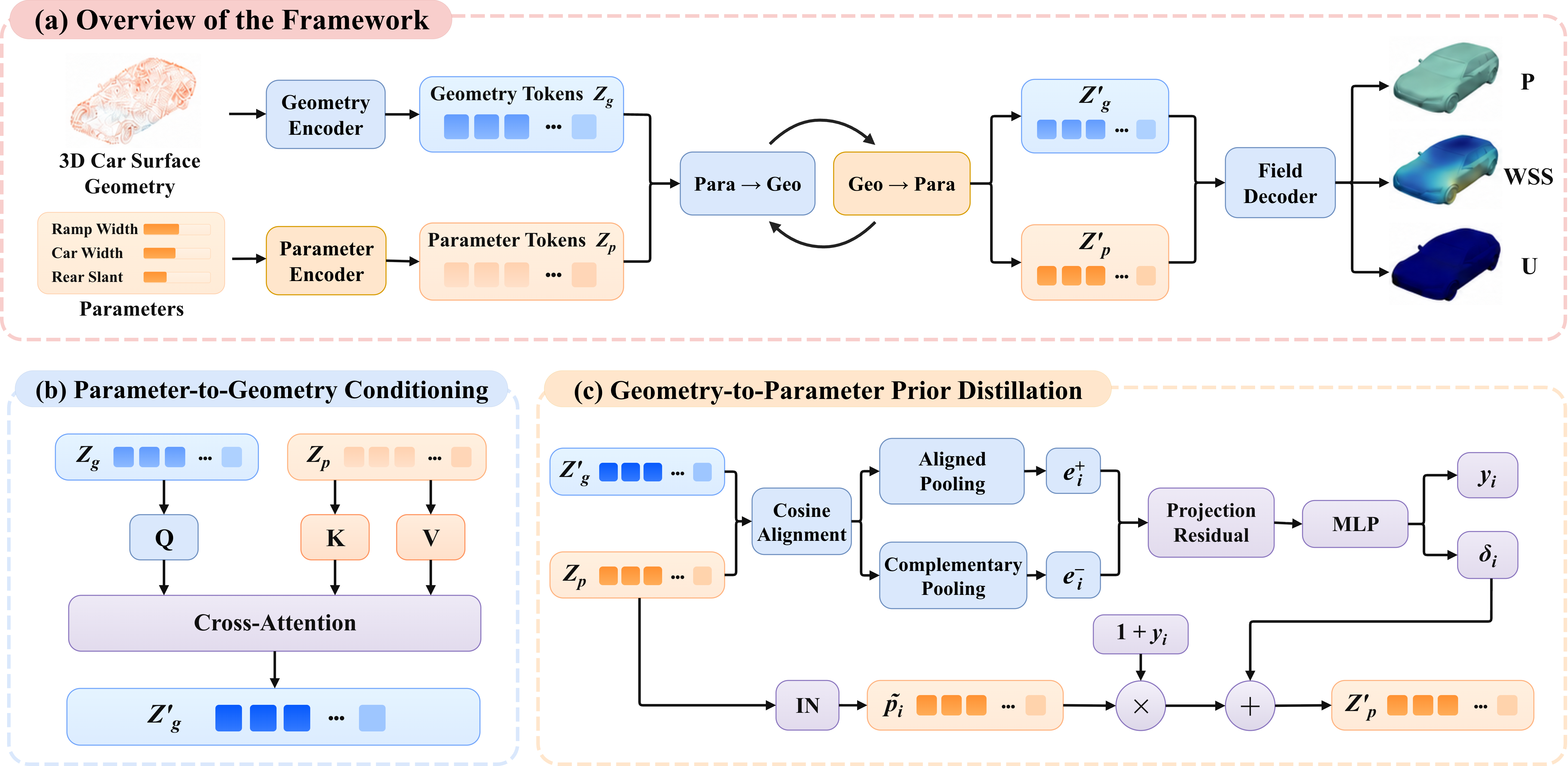}
    \caption{Framework overview. Parameters guide geometry encoding, and the resulting geometry features refine parameter representations.}
    \label{fig:architecture}
\end{figure*}

\section{Methodology}

\subsection{Problem Formulation}

Given the original surface point set and parameter vector for a case,
we predict the aerodynamic fields at prescribed locations
(Fig.~\ref{fig:architecture}(a)). On DrivAerNet++, the parameters
describe the vehicle design and operating conditions. The targets are
pressure, the three Cartesian components of wall shear stress (WSS),
and velocity. Since the CFD meshes have no pointwise correspondence
across vehicles, we assign the valid CFD samples of each field to a
common $32\times64\times96$ lattice and use the mean within each
occupied cell as the target. This shared spatial frame also allows
flow fields from different designs to be compared over the same
region. The geometry encoder takes the original surface point set as
input. On AirfRANS, the parameters specify the freestream conditions,
and we predict the two in-plane velocity components, pressure, and
turbulent viscosity at the benchmark prediction locations.

\subsection{Geometry and Parameter Encoding}

To let each geometry feature draw on the parameters independently,
we encode the two inputs as separate token sequences. The geometry
encoder maps the surface point set to $N_g=12$ geometry tokens, with
$g_j$ denoting the $j$th token. The parameter encoder maps the
parameter vector to $N_p$ parameter tokens, with $p_i$ denoting the
$i$th token. Both sequences have feature width $d$. We retain the
individual tokens through both interactions before pooling them.
Different geometry tokens can therefore retrieve different information
from the same parameters, and each parameter token can receive a
distinct update from the same shape.

\subsection{Parameter-to-Geometry Conditioning}

The first interaction selects the parameter information relevant to
each geometry token (Fig.~\ref{fig:architecture}(b)). A learned
projection maps $g_j$ to a query $q_j$, while two projections map
$p_i$ to a key $k_i$ and a value $v_i$. Queries and keys have width
$d$. For geometry token $j$, the attention weight assigned to
parameter token $i$ is
$a_{ji}=\operatorname{softmax}_{i}(q_j^\top k_i/\sqrt{d})$.
The dot product measures the match between the geometry query and
the parameter key, and division by $\sqrt{d}$ controls the scale of
the score. The softmax runs over parameter tokens for a fixed $j$,
so $a_{ji}$ gives the relative contribution of parameter $i$ to this
geometry token.

We use these weights to update the geometry representation:
\begin{equation}
    g'_j = \operatorname{LN}\!\left(
        g_j + W_o\!\left(\sum_{i=1}^{N_p} a_{ji}v_i\right)
    \right).
\end{equation}
The weighted sum collects the parameter features selected by $g_j$.
The learned output map $W_o$ returns this sum to the geometry feature
space. We add it to the original token and apply layer normalization
$\operatorname{LN}$. The resulting token $g'_j$ carries its geometric
features forward together with the parameter context selected by its
own query. These conditioned geometry tokens supply the prior for
the reverse interaction.

\subsection{Geometry-to-Parameter Prior Distillation}

The reverse interaction refines each parameter token using the current
shape (Fig.~\ref{fig:architecture}(c)). This requires two decisions:
how strongly each geometry token matches the parameter, and how much
of the information retrieved from the remaining tokens is already
present in the matched features. We make the first decision when
pooling geometry tokens and the second by comparing the directions
of the pooled features.

\paragraph{Pooling geometry by alignment.}
For parameter token $i$, we project $p_i$ and each conditioned
geometry token $g'_j$ into a common space, obtaining $u_i$ and $t_j$,
respectively. Their alignment weight is
$\beta_{ij}=\operatorname{softmax}_{j}\bigl(\tau\cos(u_i,t_j)\bigr)$.
Cosine similarity measures agreement between feature directions, and
the positive scale $\tau$ controls how concentrated the weights are.
Here the softmax runs over geometry tokens for a fixed parameter.
A larger $\beta_{ij}$ therefore gives geometry token $j$ more
influence on the aligned summary for parameter $i$.

To draw more heavily on geometry that received less weight in this
summary, we form a second set of weights,
$\bar{\beta}_{ij}=(1-\beta_{ij})/(N_g-1)$. A high alignment weight
gives a low complementary weight. For a fixed $i$, the alignment
weights sum to one, so their complements sum to $N_g-1$. Dividing
by this quantity gives the second pool unit total weight as well.

Both branches use the same pooling operation. Let $b$ denote the
aligned branch $(+)$ or the complementary branch $(-)$, with
$w_{ij}^{+}=\beta_{ij}$ and $w_{ij}^{-}=\bar{\beta}_{ij}$. The
geometry summary for parameter $i$ in branch $b$ is
\begin{equation}
    e_i^{b} = h_b\!\left(
        \sum_{j=1}^{N_g} w_{ij}^{b}\,v_b(g'_j)
    \right).
\end{equation}
Each branch extracts features from the geometry tokens through its own
value map $v_b$ and transforms the pooled features through a learned
map $h_b$. The branches can thus extract different attributes from
the same tokens and express them in a common feature space. The
aligned summary $e_i^+$ draws most heavily on geometry that matches
the parameter and establishes a reference direction. The candidate
summary $e_i^-$ gives more weight to the other tokens, whose features
may still have a component along that direction.

\paragraph{Removing the aligned component.}
We subtract the projection of the candidate onto the aligned summary
and use the residual for the parameter update:
\begin{equation}
    r_i = e_i^- -
    \langle e_i^-,\widehat{e}_i^+\rangle\,\widehat{e}_i^+ .
\end{equation}
Here $\widehat{e}_i^+$ is the unit vector along $e_i^+$, taken as
zero when $e_i^+=0$, and $\langle\cdot,\cdot\rangle$ denotes the
inner product. If the candidate is parallel to the reference
direction, the projection accounts for the entire candidate and
$r_i$ vanishes. If the two summaries are orthogonal, the candidate
passes through in full. Thus, even when the branches draw primarily
on different tokens, the aligned summary still determines which
component of the candidate reaches the parameter update.

\paragraph{Modulating parameter features.}
A learned map converts $r_i$ into two $d$-dimensional vectors, a
scale adjustment $\gamma_i$ and a shift $\delta_i$. Let $\tilde p_i$
denote token $i$ after instance normalization of the parameter
sequence. Its updated representation is
$p'_i=(1+\gamma_i)\odot\tilde p_i+\delta_i$, where $\odot$ denotes
elementwise multiplication. The scale is centered on one, so a zero
scale adjustment leaves the corresponding feature at unit gain.
Through these featurewise scales and shifts, the current shape
adjusts how each parameter is represented for field prediction.

\subsection{Spatial Decoding}

The decoder converts the two updated token sequences into spatially
varying fields. We average the geometry tokens $g'_j$ and the
parameter tokens $p'_i$ separately to obtain two vectors for each
case. The first summarizes shape features after they have incorporated
the parameter conditions. The second summarizes parameter features
after they have been adjusted for the current shape.

On DrivAerNet++, a positional adapter maps these vectors to an
$8\times16\times24$ latent grid, which the field decoder maps to
the $32\times64\times96$ output fields. All sites in a case share
the same geometry and parameter summaries. The adapter produces a
distinct feature representation at each grid position, allowing the
decoder to predict different field values near the vehicle body and
in the downstream wake.

\subsection{Training Objective}

We train the model using valid CFD observations for each physical
field. The main experiments assign equal weight to the per-field
reconstruction losses. On DrivAerNet++, a cell contributes to the
loss and evaluation for a given field only if it contains valid
samples of that field. In particular, WSS supervision is restricted
to cells containing wall observations. The reported grid errors
therefore measure prediction accuracy for cell-averaged CFD fields.

The field reconstruction loss trains both geometry branches through
the projection residual. The complementary branch learns the candidate
features supplied to each parameter, and the aligned branch learns
the reference direction used to remove their overlapping component.

\begin{table*}[t]
\centering
\begingroup
\small
\setlength{\tabcolsep}{1mm}
\newcommand{\aeroerr}[2]{#1\,\(\pm\)\,#2}
\newcommand{\aerobest}[2]{{\bfseries\boldmath\aeroerr{#1}{#2}}}

\begin{tabular*}{\textwidth}{@{\extracolsep{\fill}}l*{6}{c}@{}}
\toprule
\multicolumn{7}{c}{\textit{DrivAerNet++}~\cite{elrefaie2024drivaernetnips}} \\
\addlinespace[2pt]
& \multicolumn{2}{c}{Pressure (\(p\))}
& \multicolumn{2}{c}{WSS}
& \multicolumn{2}{c}{Velocity} \\
\cmidrule(lr){2-3}\cmidrule(lr){4-5}\cmidrule(lr){6-7}
Model
& RMSE\(\downarrow\) & Rel\(L_2\)\(\downarrow\)
& RMSE (\(\times 10^{-3}\))\(\downarrow\) & Rel\(L_2\)\(\downarrow\)
& RMSE\(\downarrow\) & Rel\(L_2\)\(\downarrow\) \\
\midrule
GCNN
& \aeroerr{2.574}{0.080} & \aeroerr{0.216}{0.007}
& \aeroerr{2.216}{0.073} & \aeroerr{0.565}{0.008}
& \aeroerr{4.395}{0.050} & \aeroerr{0.453}{0.005} \\
PointNet
& \aeroerr{2.424}{0.073} & \aeroerr{0.205}{0.006}
& \aeroerr{2.167}{0.068} & \aeroerr{0.554}{0.008}
& \aeroerr{4.369}{0.049} & \aeroerr{0.452}{0.004} \\
RegDGCNN
& \aeroerr{2.510}{0.011} & \aeroerr{0.207}{0.010}
& \aeroerr{2.443}{0.075} & \aeroerr{0.626}{0.002}
& \aeroerr{4.364}{0.039} & \aeroerr{0.448}{0.004} \\
GNOT
& \aeroerr{3.314}{0.045} & \aeroerr{0.618}{0.002}
& \aeroerr{2.510}{0.012} & \aeroerr{0.729}{0.001}
& \aeroerr{5.218}{0.018} & \aeroerr{0.561}{0.002} \\
MIONet
& \aeroerr{4.886}{0.031} & \aeroerr{0.584}{0.009}
& \aeroerr{3.401}{0.010} & \aeroerr{0.891}{0.011}
& \aeroerr{5.334}{0.002} & \aeroerr{0.583}{0.002} \\
AB-UPT
& \aeroerr{2.311}{0.050} & \aeroerr{0.187}{0.002}
& \aeroerr{2.094}{0.020} & \aeroerr{0.529}{0.002}
& \aeroerr{4.314}{0.008} & \aeroerr{0.442}{0.001} \\
GAOT
& \aeroerr{2.410}{0.055} & \aeroerr{0.196}{0.002}
& \aeroerr{2.132}{0.016} & \aeroerr{0.557}{0.003}
& \aeroerr{4.343}{0.098} & \aeroerr{0.447}{0.009} \\
\addlinespace[2pt]
\textbf{Ours}
& \aerobest{2.102}{0.066} & \aerobest{0.176}{0.006}
& \aerobest{1.995}{0.061} & \aerobest{0.511}{0.007}
& \aerobest{4.252}{0.045} & \aerobest{0.435}{0.004} \\
\midrule
\end{tabular*}\par

\begin{tabular*}{\textwidth}{@{\extracolsep{\fill}}l*{5}{c}@{}}
\multicolumn{6}{c}{\textit{AirfRANS}~\cite{bonnet2022airfrans}} \\
\addlinespace[2pt]
Model
& \(U_x\downarrow\)
& \(U_y\downarrow\)
& \(p\) (\(\times 10^{-2}\))\(\downarrow\)
& \(\nu_t\downarrow\)
& Mean\(\downarrow\) \\
\midrule
GCNN
& \aeroerr{0.0253}{0.0006} & \aeroerr{0.0259}{0.0008}
& \aeroerr{0.0121}{0.0004} & \aeroerr{0.2225}{0.0053}
& \aeroerr{0.0684}{0.0014} \\
PointNet
& \aeroerr{0.0349}{0.0010} & \aeroerr{0.0343}{0.0008}
& \aeroerr{0.0122}{0.0004} & \aeroerr{0.2170}{0.0089}
& \aeroerr{0.0716}{0.0025} \\
RegDGCNN
& \aeroerr{0.0330}{0.0010} & \aeroerr{0.0336}{0.0012}
& \aeroerr{0.0118}{0.0003} & \aeroerr{0.1843}{0.0053}
& \aeroerr{0.0628}{0.0014} \\
GNOT
& \aeroerr{0.0272}{0.0020} & \aeroerr{0.0266}{0.0018}
& \aeroerr{0.0125}{0.0003} & \aeroerr{0.2706}{0.0025}
& \aeroerr{0.0811}{0.0011} \\
MIONet
& \aeroerr{0.0331}{0.0011} & \aeroerr{0.0337}{0.0013}
& \aeroerr{0.0116}{0.0001} & \aeroerr{0.2900}{0.0063}
& \aeroerr{0.0892}{0.0017} \\
AB-UPT
& \aeroerr{0.0233}{0.0002} & \aeroerr{0.0237}{0.0003}
& \aeroerr{0.0111}{0.0004} & \aerobest{0.1653}{0.0055}
& \aerobest{0.0531}{0.0014} \\
GAOT
& \aeroerr{0.0255}{0.0004} & \aeroerr{0.0251}{0.0003}
& \aeroerr{0.0112}{0.0001} & \aeroerr{0.1659}{0.0026}
& \aeroerr{0.0542}{0.0007} \\
\addlinespace[2pt]
\textbf{Ours}
& \aerobest{0.0225}{0.0006} & \aerobest{0.0229}{0.0008}
& \aerobest{0.0109}{0.0006} & \aeroerr{0.1685}{0.0037}
& \aeroerr{0.0535}{0.0010} \\
\bottomrule
\end{tabular*}\par
\endgroup

\caption{Prediction errors on DrivAerNet++ and AirfRANS. Bold indicates the lowest mean error in each column.}
\label{tab:main_comparison_combined}
\end{table*}

\begin{figure*}[!htbp]
    \centering
    \begin{minipage}[t]{0.49\textwidth}
        \centering
        \includegraphics[
            page=1,
            width=\linewidth
        ]{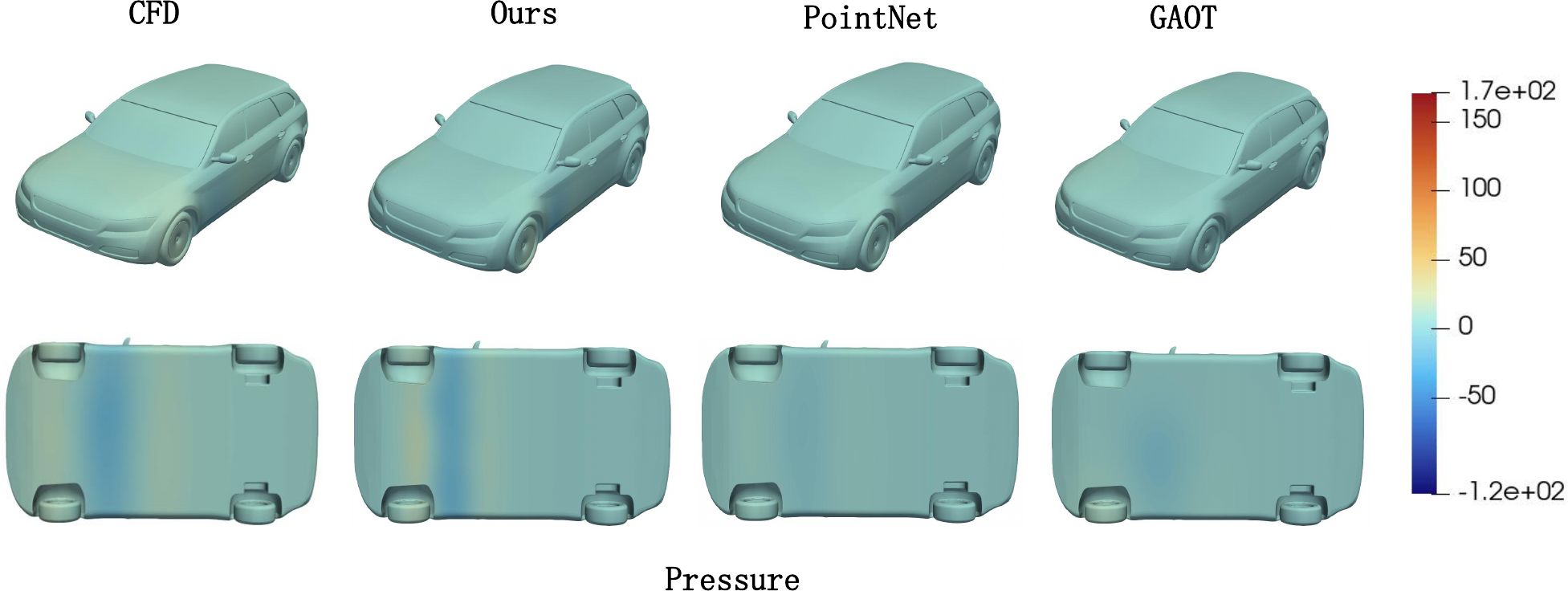}
        \captionof{figure}{In-distribution pressure comparison on DrivAerNet++.}
        \label{fig:car1}
    \end{minipage}
    \hfill
    \begin{minipage}[t]{0.49\textwidth}
        \centering
        \includegraphics[
            page=3,
            width=\linewidth
        ]{Figures/View.pdf}
        \captionof{figure}{In-distribution velocity comparison on DrivAerNet++.}
        \label{fig:car2}
    \end{minipage}
\end{figure*}

\begin{figure*}[!htbp]
    \centering
    \begin{minipage}[t]{0.49\textwidth}
        \centering
        \includegraphics[
            page=7,
            width=\linewidth
        ]{Figures/View.pdf}
        \captionof{figure}
        {OOD pressure comparison on DrivAerNet++ with an unseen vehicle geometry.}
        \label{fig:car3}
    \end{minipage}
    \hfill
    \begin{minipage}[t]{0.49\textwidth}
        \centering
        \includegraphics[
            page=9,
            width=\linewidth
        ]{Figures/View.pdf}
        \captionof{figure}
        {OOD velocity comparison on DrivAerNet++ with an unseen vehicle geometry.}
        \label{fig:car4}
    \end{minipage}
\end{figure*}

\section{Experiments}

\subsection{Experimental Setup}

\paragraph{Data and protocols.}
We evaluate predictive accuracy on two aerodynamic tasks: external flow
around vehicles on DrivAerNet++~\cite{elrefaie2024drivaernetnips}
and flow around airfoils on AirfRANS~\cite{bonnet2022airfrans}.
DrivAerNet++ provides surface geometries, associated parameters, and
steady-state RANS solutions for three vehicle configurations:
\textit{Fastback}, \textit{Estateback}, and \textit{Notchback}.
We evaluate predictions of pressure, wall shear stress (WSS), and velocity.
On AirfRANS, we follow the official \emph{Full} task protocol and predict
the two velocity components $U_x$ and $U_y$, pressure $p$, and turbulent
kinematic viscosity $\nu_t$.

We compare our method with seven baselines on both benchmarks.
GCNN~\cite{ogoke2021gcnn}, PointNet~\cite{qi2017pointnet},
RegDGCNN~\cite{elrefaie2024drivaernet}, AB-UPT~\cite{alkin2025abupt},
and GAOT~\cite{wen2025gaot} use point clouds to represent the geometry,
while GNOT~\cite{hao2023gnot} and MIONet~\cite{jin2022mionet} take
the parameter vector as input. Our method uses both inputs.
To assess the effect of the additional input, we also evaluate all seven
baselines on DrivAerNet++ with parameter vectors added to the five
point-cloud models and point clouds added to the two parameter-based models.
As shown in Table~\ref{tab:single_modality_compare}, adding the second
input yields no consistent improvement and increases prediction error
for some baselines. We therefore retain each baseline's original input
configuration in the main comparison. Within each benchmark, we evaluate
all methods on the same test cases using the same metrics.

\paragraph{Evaluation metrics.}
On DrivAerNet++, we report the root mean squared error (RMSE) and relative
$\ell_2$ error for each field after restoring predictions and references
to physical units. For field $c$ in test case $i$, let
$\hat{\mathbf{y}}_i^c$ and $\mathbf{y}_i^c$ denote the predicted and
reference values, respectively, stacked over all valid cells and evaluated
components. Let $n_i^c$ denote the number of scalar entries in each vector
and $N$ the number of test cases. RMSE weights all scalar entries equally
and retains the physical units of the field:
\begin{equation}
    \mathrm{RMSE}_c =
    \sqrt{
        \frac{\sum_{i=1}^{N}
        \lVert \hat{\mathbf{y}}_i^c - \mathbf{y}_i^c \rVert_2^2}
        {\sum_{i=1}^{N} n_i^c}
    }.
    \label{eq:drivaer_rmse}
\end{equation}
Relative $\ell_2$ error normalizes the error by the reference norm
within each case and then weights all cases equally:
\begin{equation}
    \mathrm{RelL2}_c =
    \frac{1}{N} \sum_{i=1}^{N}
    \frac{\lVert \hat{\mathbf{y}}_i^c - \mathbf{y}_i^c \rVert_2}
         {\lVert \mathbf{y}_i^c \rVert_2 + \varepsilon}.
    \label{eq:drivaer_rell2}
\end{equation}
We set $\varepsilon=10^{-8}$ so that the ratio remains defined when
the reference norm is zero.

On AirfRANS, we report the standardized mean squared error (MSE) for
each of the four variables. We standardize predictions and references
using the training-set mean and standard deviation of the corresponding
variable, then average the squared errors over all evaluation points
pooled across test cases. The Mean column reports the unweighted
arithmetic mean of the four variable-wise MSEs. For both datasets, we
compute every metric separately for each independent run and report its
mean and standard deviation across random seeds.

\begin{table*}[t]
\centering
\begingroup
\small
\setlength{\tabcolsep}{1mm}
\newcommand{\aeroerr}[2]{#1\,\(\pm\)\,#2}
\newcommand{\aerobest}[2]{{\bfseries\boldmath\aeroerr{#1}{#2}}}

\begin{tabular*}{\textwidth}{@{\extracolsep{\fill}}l*{6}{c}@{}}
\toprule
& \multicolumn{2}{c}{Pressure (\(p\))}
& \multicolumn{2}{c}{WSS}
& \multicolumn{2}{c}{Velocity} \\
\cmidrule(lr){2-3}\cmidrule(lr){4-5}\cmidrule(lr){6-7}
Model
& RMSE\(\downarrow\) & Rel\(L_2\)\(\downarrow\)
& RMSE (\(\times 10^{-3}\))\(\downarrow\) & Rel\(L_2\)\(\downarrow\)
& RMSE\(\downarrow\) & Rel\(L_2\)\(\downarrow\) \\
\midrule
GCNN
& \aeroerr{2.659}{0.094} & \aeroerr{0.223}{0.008}
& \aeroerr{2.398}{0.078} & \aeroerr{0.610}{0.009}
& \aeroerr{4.382}{0.052} & \aeroerr{0.451}{0.005} \\
PointNet
& \aeroerr{2.604}{0.064} & \aeroerr{0.221}{0.007}
& \aeroerr{2.458}{0.071} & \aeroerr{0.624}{0.009}
& \aeroerr{4.348}{0.047} & \aeroerr{0.450}{0.004} \\
RegDGCNN
& \aeroerr{2.676}{0.031} & \aeroerr{0.221}{0.008}
& \aeroerr{2.635}{0.079} & \aeroerr{0.674}{0.006}
& \aeroerr{4.352}{0.036} & \aeroerr{0.447}{0.004} \\
GNOT
& \aeroerr{3.458}{0.057} & \aeroerr{0.642}{0.006}
& \aeroerr{2.742}{0.029} & \aeroerr{0.796}{0.008}
& \aeroerr{5.229}{0.031} & \aeroerr{0.562}{0.004} \\
MIONet
& \aeroerr{4.842}{0.043} & \aeroerr{0.578}{0.009}
& \aeroerr{3.522}{0.034} & \aeroerr{0.918}{0.011}
& \aeroerr{5.381}{0.027} & \aeroerr{0.588}{0.004} \\
AB-UPT
& \aeroerr{2.389}{0.076} & \aeroerr{0.193}{0.004}
& \aeroerr{2.226}{0.035} & \aeroerr{0.563}{0.006}
& \aeroerr{4.358}{0.028} & \aeroerr{0.447}{0.003} \\
GAOT
& \aeroerr{2.482}{0.064} & \aeroerr{0.202}{0.004}
& \aeroerr{2.304}{0.041} & \aeroerr{0.602}{0.007}
& \aeroerr{4.397}{0.071} & \aeroerr{0.453}{0.006} \\
\bottomrule
\end{tabular*}\par
\endgroup

\caption{Effect of additionally providing parameters or geometric information to representative baseline models. }
\label{tab:single_modality_compare}
\end{table*}

\begin{figure}[t]
    \centering
    \includegraphics[width=\columnwidth,height=6cm]{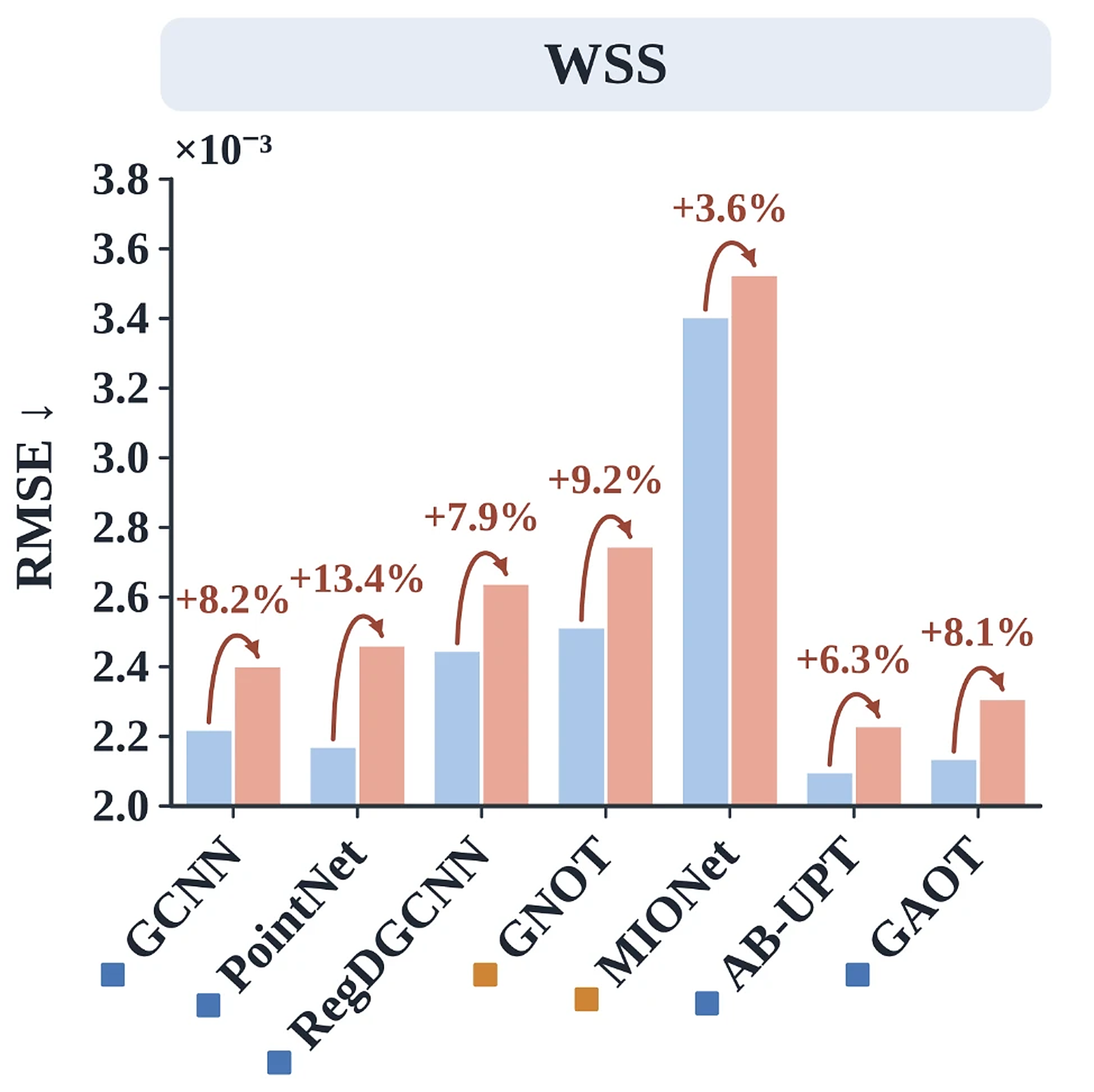}
    \caption{WSS field prediction performance under different input configurations.}
    \label{fig:dual}
\end{figure}

\subsection{Prediction Accuracy}

Our method improves pressure and velocity prediction across both automotive and airfoil flows, despite the differences in geometry and flow conditions between the two benchmarks (Table~\ref{tab:main_comparison_combined}). On DrivAerNet++, this advantage extends to wall shear stress, showing that the method can resolve surface shear alongside the pressure and velocity fields.

The spatial benefit is clearest in the velocity field. Our method captures the overall surface pressure pattern (Fig.~\ref{fig:car1}) and closely reproduces the location and extent of the high-velocity region in the CFD reference (Fig.~\ref{fig:car2}). In particular, it preserves the broad span of this region across the central part of the vehicle in the projected view, where PointNet and GAOT underestimate its extent.

\subsection{Baseline Performance with Dual Inputs}

Augmenting each baseline with geometry or parameters yields no consistent gain under its existing fusion scheme. The clearest pattern emerges for wall shear stress (WSS). Relative to its original configuration, every baseline incurs higher WSS error when given the additional input. The magnitude of this degradation varies across architectures, but the trend holds for both RMSE and relative $L_2$ error (Tables~\ref{tab:main_comparison_combined} and~\ref{tab:single_modality_compare}, Fig.~\ref{fig:dual}).

Access to both inputs alone therefore cannot explain the accuracy of our method. For several baselines, the same input change slightly improves velocity prediction while degrading WSS prediction, indicating that the benefit of the additional information depends on the target field. Our asymmetric fusion mechanism preserves the complementary information that geometry and parameters contribute to field prediction. With both inputs available to all models, our method achieves lower errors than the baselines across pressure, WSS, and velocity.

\subsection{Cross-Vehicle Generalization}

We train on the E- and F-family configurations \texttt{E\_S\_WWC\_WM} and \texttt{F\_S\_WWS\_WM} and test on two configurations from the unseen N family, \texttt{N\_S\_WW\_WM} and \texttt{N\_S\_WWC\_WM}. Under this cross-vehicle split, our method retains the lowest prediction errors for pressure, wall shear stress, and velocity (Fig.~8).

This generalization also extends to the spatial structure of the flow on an unseen vehicle. The methods predict similar overall pressure distributions (Fig.~\ref{fig:car3}), but the velocity field reveals a clearer distinction (Fig.~\ref{fig:car4}). On the N-family vehicle shown, our method captures both the location and the extent of the high-velocity region in the CFD reference, while several baselines underestimate how far it extends across the vehicle. This agreement indicates that the model can recover the spatial scale of a local flow feature even when the vehicle geometry changes.

\begin{figure*}[t]
    \centering
    \includegraphics[width=\textwidth]{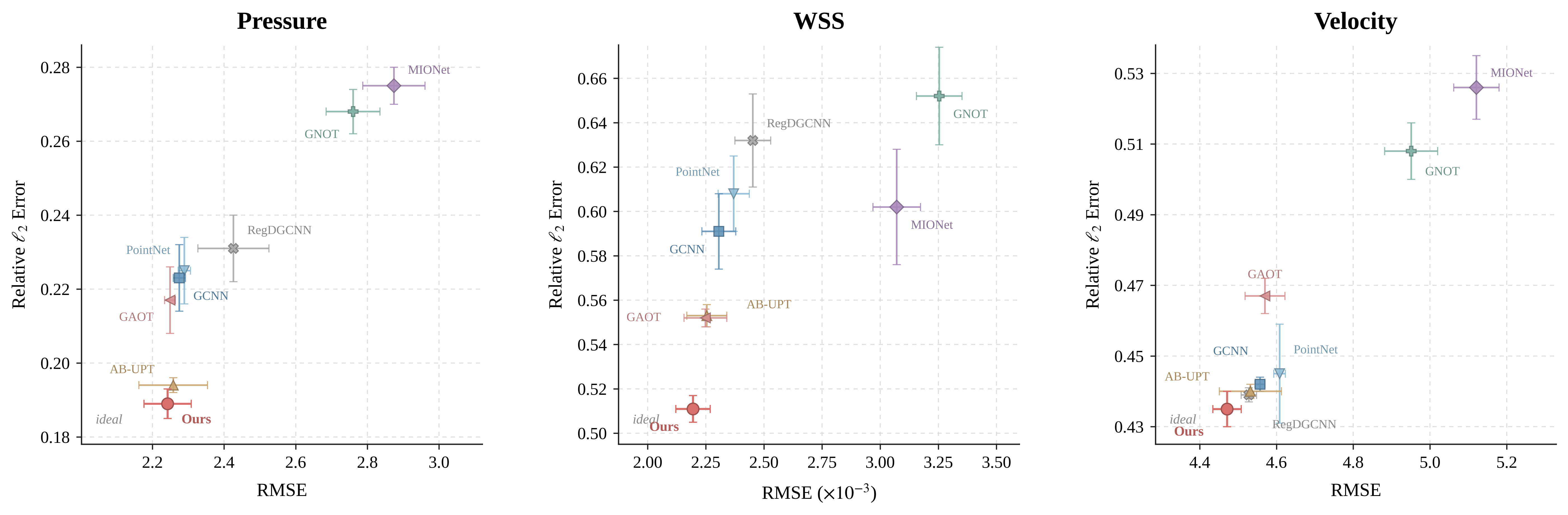}
    \caption{Cross-vehicle generalization on DrivAerNet++. Each panel compares RMSE and relative $\ell_2$ error for one field, with lower values on both axes indicating better performance.}
    \label{fig:cross}
\end{figure*}

\begin{figure}[t]
    \centering
    \includegraphics[width=\columnwidth]{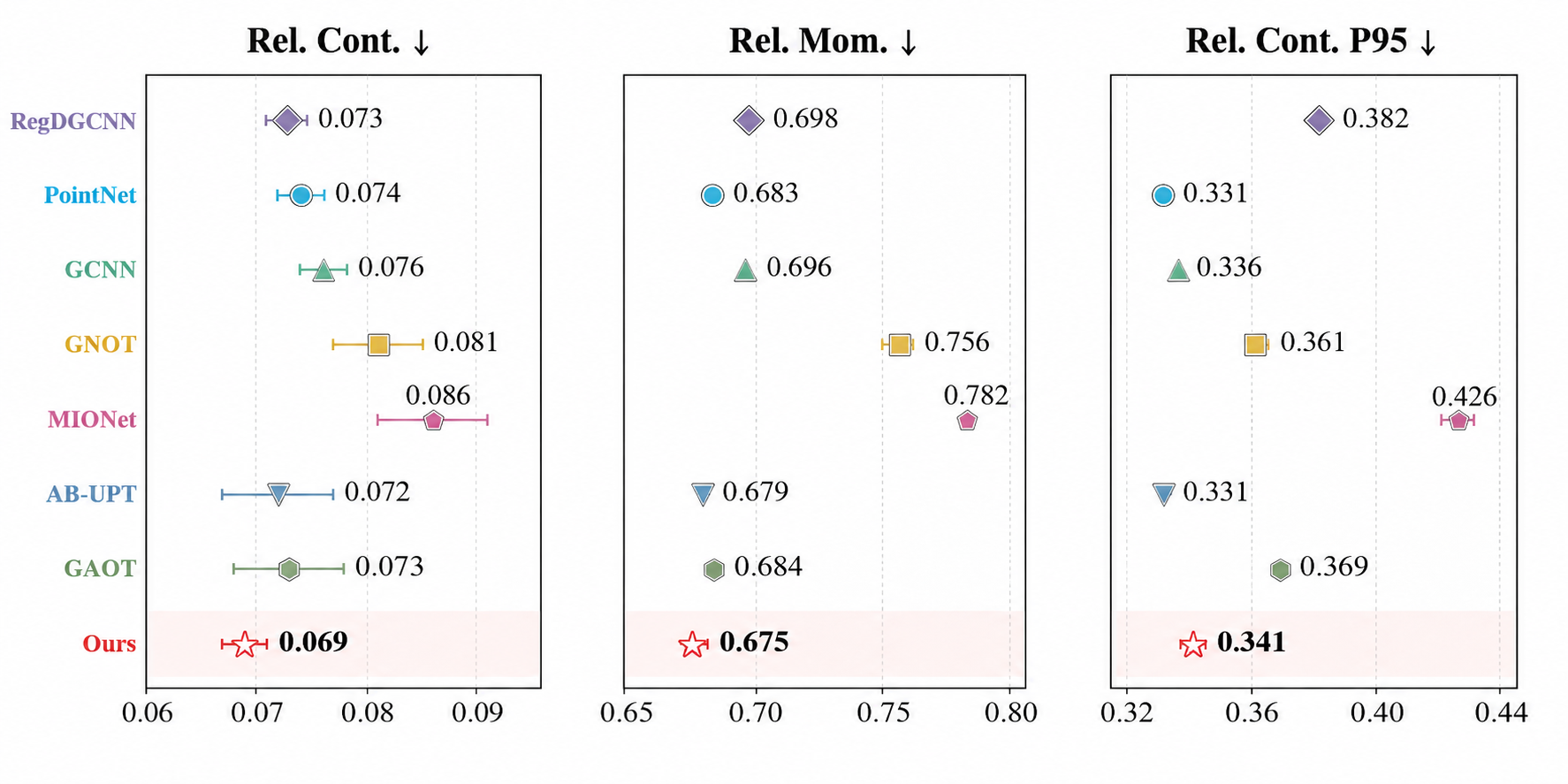}
    \caption{Evaluation of physical consistency in aerodynamic predictions.}
    \label{fig:physical}
\end{figure}

\subsection{Physical Consistency Analysis}
\label{sec:physical_consistency}

We evaluate incompressibility and steady resolved momentum balance on the common grid. At each valid grid point, we normalize the absolute divergence of the predicted velocity by the Frobenius norm of its local gradient. The mean of this residual (Rel.\ Cont.) measures the average departure from incompressibility, while its 95th percentile (Rel.\ Cont.\ P95) characterizes larger local violations. To assess momentum balance, we compute the $\ell_1$ norm of the net imbalance among the convective, pressure-gradient, and viscous terms and normalize it by the sum of their individual $\ell_1$ norms. Rel.\ Mom.\ is the mean of this normalized residual over valid grid points. Lower values are better for all three metrics.

Our method achieves the lowest mean residuals for both continuity and resolved momentum (Fig.~\ref{fig:physical}). On average, its predicted velocity field more closely satisfies incompressibility, and its predicted pressure and velocity fields yield a closer balance among the resolved momentum terms. Several baselines attain lower continuity P95 values, indicating that larger local departures from incompressibility remain even as the average flow balance improves.

\subsection{Component Ablation}

\begin{figure}[t]
    \centering
    \includegraphics[
        width=\columnwidth
    ]{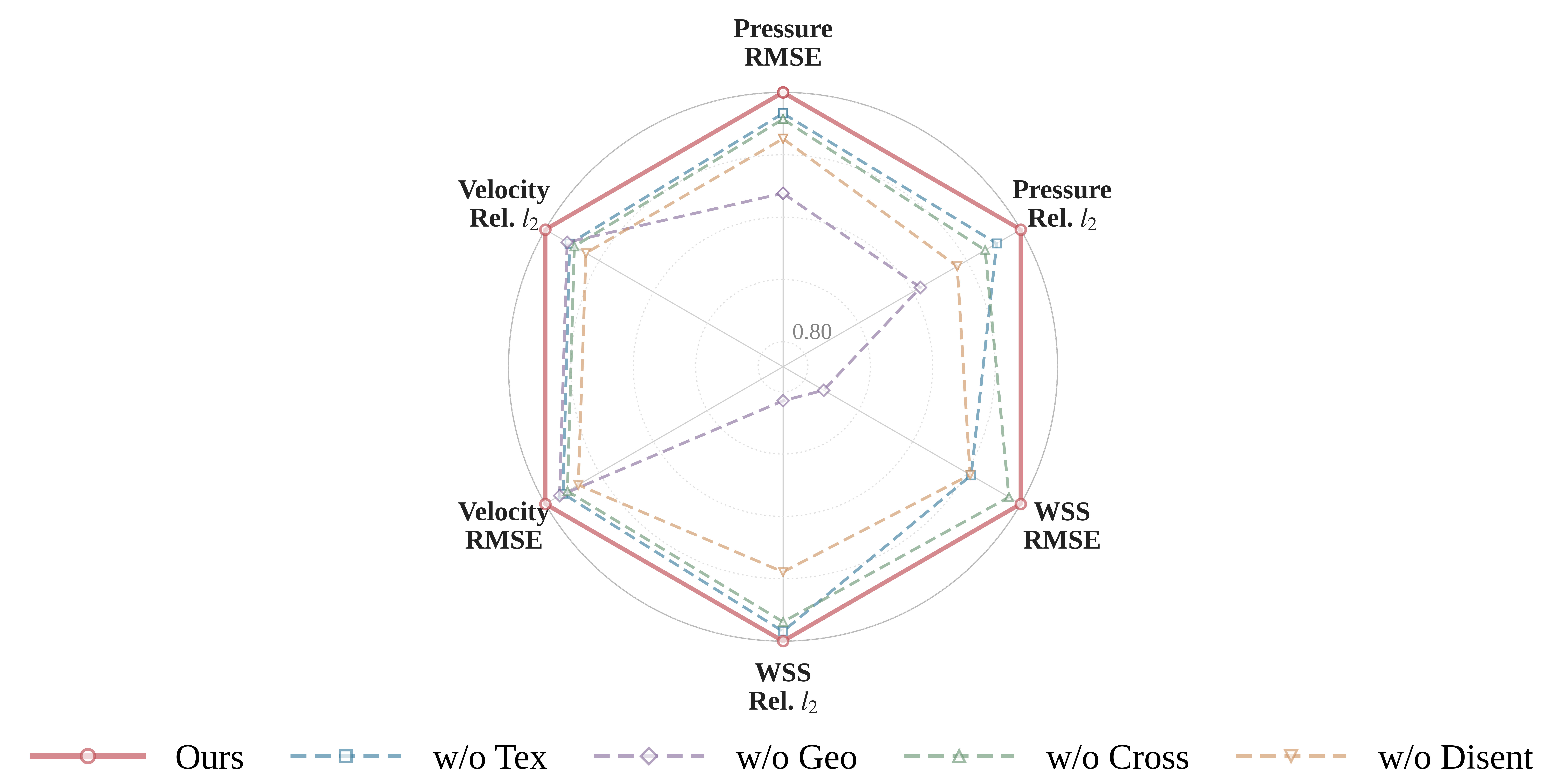}
    \caption{Ablation study of individual architectural components.}
    \label{fig:ablation}
\end{figure}

Removing asymmetric disentanglement increases prediction errors for pressure, wall shear stress (WSS), and velocity (Fig.~\ref{fig:ablation}). Its effect is clearest for velocity, where the increases in both RMSE and relative $\ell_2$ error exceed those of every other ablation, including removal of either the geometry or the parameter branch. This pattern indicates that asymmetric disentanglement helps the model exploit complementary information from the two inputs, with a particularly strong benefit for velocity prediction. The geometry branch plays its most important role in predicting surface quantities, as its removal produces the largest increases in both pressure and WSS errors.

The remaining ablations clarify the contribution of asymmetric disentanglement beyond cross-modal interaction. Removing the design-parameter branch increases all six error metrics, as does disabling cross-modal interaction while retaining both inputs. The most direct evidence comes from the variant that retains both branches and their interaction. Removing only asymmetric disentanglement from this configuration still reduces accuracy across all three fields. This controlled comparison isolates the contribution of disentanglement within the full model and shows that it improves prediction even after geometry and parameters have been coupled.

\section{Conclusion}

Surrogate models for high-fidelity physical simulation often emphasize geometry and underuse design parameters. Geometry describes domain boundaries and local shape, while parameters encode the design choices that determine the overall configuration. We introduced asymmetric prior distillation to exploit these complementary descriptions in operator learning. Parameters guide local geometric feature extraction, and geometry guides the parameter branch to retain information that complements the shape representation. This interaction requires neither an external teacher nor an auxiliary distillation loss. In aerodynamic prediction, dual-input baselines show inconsistent gains across fields. Our framework achieves lower pressure and velocity errors, retains this advantage on held-out vehicle configurations, and yields lower mean residuals for continuity and resolved momentum balance. These findings suggest that aligning information exchange with the physical roles of global parameters and local geometry can improve field prediction and generalization to new configurations.

\section{Acknowledgments}

This work was supported in part by the National Natural Science Foundation of China under Grant No. 62276222 and No. 52535009.

\bibliography{aaai2027}

\end{document}